# Validation of Moremi Asabia Agent on the Ethio-CXR Dataset: A Radiologist-Reviewed Diagnostic Accuracy Study

Osman Tanko[1], Joshua Opare-Boateng[1], Kibrom Haftu[3], Ewunate Assaye Kassaw[2,4], Messay Gebrekidan[2], Darlington Akogo[1]

[1] minoHealth AI Labs, Accra, Ghana

[2] Tiru-Rad Diagnostics and Research Center, Addis Ababa, Ethiopia

[3] WAGLA Engineering PLC, Addis Ababa, Ethiopia

[4] University of Gondar, Gondar, Ethiopia

## Abstract

Chest radiographs guide everyday clinical decisions for heart and lung disease, but timely expert interpretation is difficult to access across most health systems worldwide. Multimodal vision-language models can now generate complete narrative reports, but systems developed predominantly on Western hospital data often misinterpret radiographs from regions with different disease patterns, varied imaging equipment, and high rates of healed tuberculosis. Moremi AI is an African-developed multimodal health AI platform; its Asabia module uses vision-language modeling with structured anatomical verification for radiograph interpretation. In this study, we conducted an independent clinical validation of Moremi Asabia using digital chest radiographs from the multicenter Ethio-CXR dataset (Ethiopia) curated by the Tiru-Rad diagnostics research team. Two senior radiologists evaluated generated narrative reports against ground-truth labels across 19 cardiopulmonary findings, with diagnostic accuracy quantified using 95% Wilson score confidence intervals. In the primary clinical radiologist validation, Moremi Asabia demonstrated strong diagnostic agreement with senior radiologists, achieving a pooled diagnostic concordance of 91.2% (92.0% for Reviewer 1, 90.3% for Reviewer 2). For the critical distinction between normal and abnormal radiographs, the model achieved a binary diagnostic accuracy of 96.0% (95% CI: [93.1%, 97.7%]), clinical sensitivity of 93.9% (95% CI: [88.0%, 97.0%]), specificity of 97.3% (95% CI: [93.8%, 98.8%]), and a positive predictive value of 95.6% (95% CI: [90.1%, 98.1%]). An exploratory analysis on enhanced Asabia Beta achieved a 96.7% detection rate across 300 scans. Systematic multi-zone anatomical review substantially reduced false-positive alerts on chronic post-tuberculosis fibrotic scarring, confirming Moremi Asabia as a dependable diagnostic triage asset for sub-Saharan healthcare systems.

# 1 Introduction

Clinicians rely on chest radiographs more than any other imaging study to diagnose acute and chronic heart and lung disease [1, 2]. Yet access to qualified radiologists varies sharply around the world. While hospitals in high-income countries typically have more than 10 radiologists for every 100,000 people, large regions of Sub-Saharan Africa, rural Latin America, and parts of Asia have fewer than one [3, 4]. Consequently, general practitioners, medical officers, and clinical officers must interpret complex radiographs without specialist oversight, leading to diagnostic delays, missed acute pathologies, and misallocated antibiotic or antitubercular therapies.

Automated computer-aided detection (CAD) systems have historically focused on narrow-band discriminative classification or heatmap bounding-box localization [5,6]. While useful for single-disease screening (such as pulmonary tuberculosis triaging), traditional CAD models do not produce the coherent, comprehensive narrative reports required for routine patient management. Recently, multimodal Vision-Language Models (VLMs) have emerged, capable of directly translating 2D thoracic imaging tokens into structured, natural language diagnostic reports [7–9].

However, translation of global VLM platforms to African healthcare systems faces significant barriers. Frontier foundation models are trained overwhelmingly on hospital datasets from North America and Europe (*e.g.*, MIMIC-CXR [10], CheXpert [2], PadChest [11]). These models show documented performance drops when exposed to cross-population domain shift [3, 12]. In particular, the high endemic burden of treated pulmonary tuberculosis in East Africa produces architectural distortion, calcified Ghon foci, and apical fibrobronchiectatic scarring that Western-trained AI systems frequently misidentify as active bacterial pneumonia or cavitation [4, 5].

Moremi AI is a specialized healthcare foundation AI ecosystem developed by minoHealth AI Labs (Accra, Ghana) [13]. Its medical imaging agent, Asabia, is designed to generate multi-zone structured reports while leveraging agentic multi-step reasoning. Preliminary evaluations in West Africa demonstrated promising diagnostic capabilities [14]. To establish true clinical generalizability, external independent validation on diverse patient populations is essential.

In this work, we present an external clinical validation of Moremi Asabia using the multicenter Ethio-CXR dataset from Ethiopia [4]. Specifically, we provide:

1. The first complete demographic and clinical profile (Table 1) of the Ethio-CXR validation cohort ($N = 300$).

2. Rigorous statistical quantification of diagnostic accuracy using two-sided 95% Wilson score confidence intervals following the STARD 2015 [15], CLAIM 2024 [16], and TRIPOD+AI [17] guidelines.

3. Clinical characterization of radiologist-AI discrepancy patterns in Sub-Saharan African radiographic practice, focusing on the diagnostic differentiation of active infection from endemic post-tuberculosis sequelae.

# 2 Methods

## 2.1 Study Design and Clinical Setting

This retrospective diagnostic accuracy study was conducted in collaboration with Tiru-Rad Diagnostics, a Radiology research lab in Addis Ababa, Ethiopia. De-identified digital chest radiographs were obtained from the curated Ethio-CXR dataset [4]. Ethical clearance and institutional exemptions for retrospective evaluation of secondary de-identified clinical imaging data were obtained in accordance with local clinical research standards.

## 2.2 Dataset Curation and Patient Selection (Ethio-CXR Cohort)

The validation cohort comprises 300 consecutive posteroanterior (PA) and anteroposterior (AP) digital chest radiographs acquired during clinical routine (Batch 01). Images were captured using digital radiography (DR) detectors and exported as high-resolution uncompressed DICOM files, subsequently converted to standard 24-bit JPEG representations while preserving diagnostic dynamic range. The cohort encompasses outpatient routine health screenings, occupational clearances, and acute emergency inpatient referrals. To optimize senior specialist clinical resources, we conducted direct dual-radiologist narrative over-read and manual case adjudication on all 300 studies (Batch 01). A further 200 consecutive studies (Batch 02) are awaiting the same review and are not part of this analysis (Section 4.5).

Inclusion Criteria: (1) Consecutive patients undergoing digital thoracic radiography in Ethiopia; (2) Standard PA or AP projection; (3) Complete anatomical coverage of lung fields and costophrenic angles; (4) Available demographic records (patient sex recorded for all 300 cases; patient age recorded for 298 cases). Exclusion Criteria: (1) Severe motion artifacts precluding diagnostic evaluation; (2) Foreign technical image corruption; (3) Non-thoracic radiographic views. Across the 300 consecutive cases, zero studies were excluded due to image degradation, reflecting routine clinical capture fidelity.

## 2.3 AI System Configuration: Moremi Asabia

Moremi AI is a multimodal healthcare artificial intelligence platform developed by minoHealth AI Labs (Accra, Ghana) [13]. Asabia is its agentic medical imaging capability designed for advanced radiograph interpretation across multiple body regions. This study evaluates its interpretation of chest radiographs. The system applies multimodal reasoning to analyse clinical radiographs and produce structured, multi-zone diagnostic narrative reports. For each evaluation study, the model receives the digital radiograph alongside patient demographic indicators (age and sex) under a standardized prompt instruction to conduct a systematic radiological analysis without prior access to clinical history or radiologist notes. All 300 evaluated Ethio-CXR radiographs represented completely unseen external test cases, and neither the imaging data nor clinical annotations were included in the system’s pre-training or fine-tuning datasets.

Standardized Anatomical Reporting Schema: Asabia structures its generated radiological findings across standardized anatomical regions: Technical Positioning and Quality, Trachea and Mediastinum, Cardiac Silhouette and Great Vessels, Hilar Regions, Lung Parenchyma, Pleural Spaces and Costophrenic Angles, Diaphragmatic Contours, and Thoracic Skeleton, concluding with a synthesized Diagnostic Impression and Actionable Clinical Summary (Figure 1).

## 2.4 Reference Standard & Annotation Framework

Two senior radiologists (Radiologist 1 and Radiologist 2) independently established ground-truth annotations before AI inference. Annotations were structured within the VGG Image Annotator (VIA) platform across 19 standardized cardiopulmonary findings: (1) Consolidation/Cavitary lesion, (2) Reticulonodular/ground-glass opacities, (3) Cardiomegaly, (4) Pleural effusion, (5) Atelectasis, (6) Pleural thickening, (7) Hilar lesions, (8) Fibrosis/scarring, (9) Pneumothorax, (10) Mediastinal/aortic lesions, (11) Pulmonary nodule, (12) Diaphragmatic abnormalities, (13) Mass, (14) Thoracic skeletal lesions, (15) Opaque hemithorax, (16) Airway abnormalities, (17) Hernia, (18) Lung cyst, and (19) Supporting medical devices. Disagreements were adjudicated by consensus review.

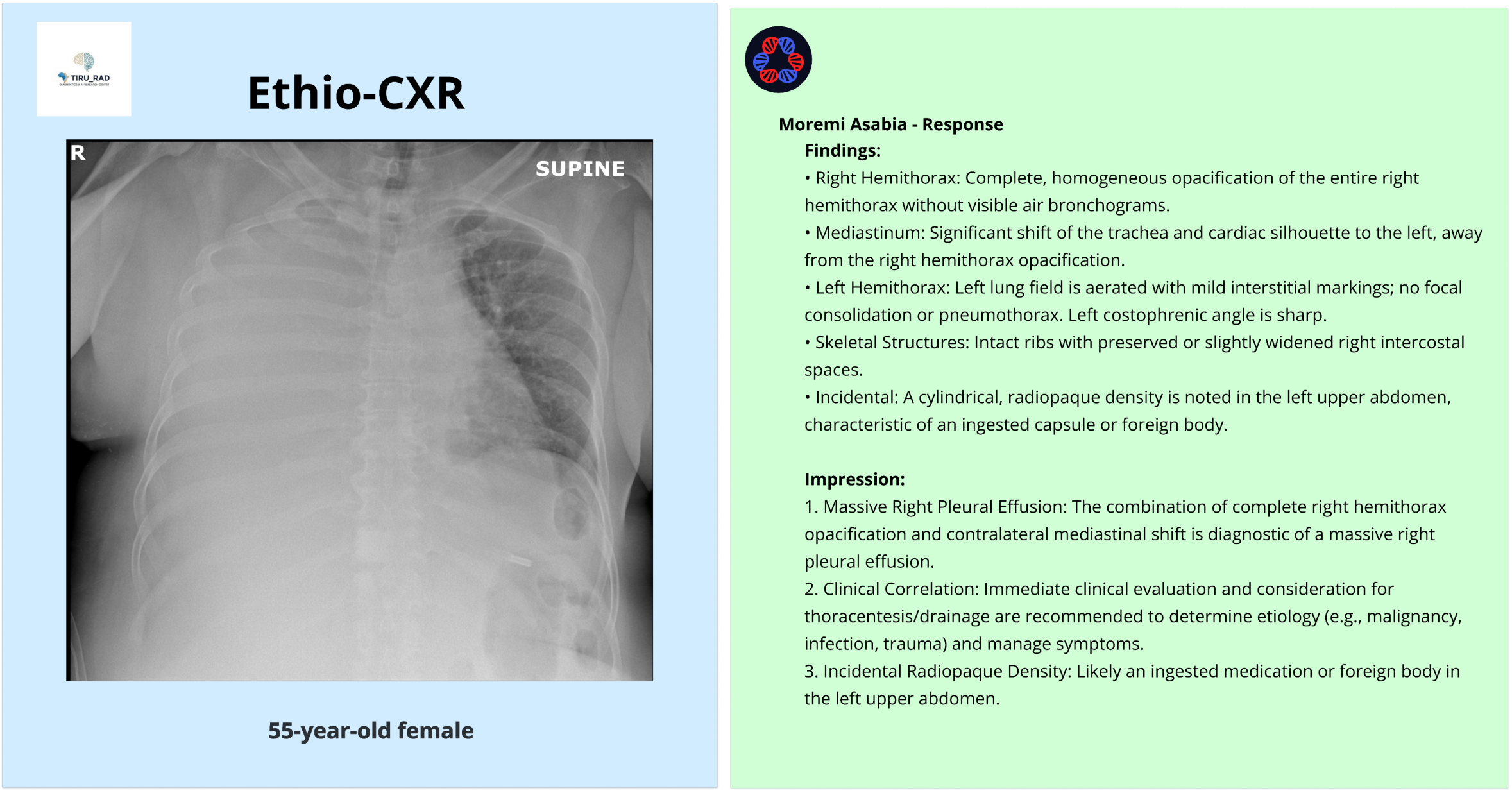

Figure 1. Representative Ethio-CXR case with the corresponding Asabia report: systematic findings by anatomical region and a numbered impression, here identifying massive right pleural effusion concordant with the reference standard.

## 2.5 Report Generation

Asabia reports were generated by submitting each radiograph to the Moremi Asabia API as a standardized image payload, and the response narratives, inference latency and token usage were recorded in structured logs. The Batch 01 reports were generated before the radiologist review. In a later automated run, all 500 studies (Batch 01 and Batch 02) were processed again through the same API; this run produced the Batch 02 reports, which are awaiting radiologist review, and the processing figures in Section 4.5.

## 2.6 Statistical Analysis & Wilson Confidence Intervals

Binary classification metrics included sensitivity (recall), specificity, positive predictive value (precision), negative predictive value, and overall concordance. In accordance with clinical trial reporting guidelines (STARD 2015 [15], TRIPOD+AI [17]), asymptotic normal approximations were avoided. Two-sided 95% confidence intervals were calculated using the Wilson score interval [18]:

$$CI95 = [ p + z^2/(2n) \pm z \cdot \sqrt{( p(1-p)/n + z^2/(4n^2) )} ] / ( 1 + z^2/n ) \qquad (1)$$

where $p$ is the observed proportion, $n$ is the effective sample size, and $z = 1.96$.

Reporting Guideline Compliance: This study is reported following STARD 2015 (Standards for Reporting of Diagnostic Accuracy Studies) [15] and CLAIM (Checklist for Artificial Intelligence in Medical Imaging) 2024 guidelines [16].

# 3 Results

## 3.1 Patient Cohort Baseline Characteristics

The 300 evaluated patients had a balanced gender distribution and a wide age span reflective of sub-Saharan hospital referral patterns (Table 1). Overall, 160 patients (53.3%) were male, and 140 (46.7%) were female. Mean patient age was 51.9 ± 20.4 years (range: 1 to 98 years, $n = 298$). Of the 300 studies, 185 cases (61.7%) were confirmed normal or unremarkable screenings, while 115 cases (38.3%) demonstrated one or more verified cardiopulmonary abnormalities, consistent with regional hospital referral prevalence.

Table 1: Baseline demographic and clinical profile of the Ethio-CXR validation cohort ($N = 300$).

| Parameter | Subgroup | Count (N) | Percent (%) |
| --- | --- | --- | --- |
| Gender | Male | 160 | 53.3% |
| | Female | 140 | 46.7% |
| Age cohort | Pediatric (< 18 yrs) | 12 | 4.0% |
| | Young Adult (18–39 yrs) | 78 | 26.0% |
| | Middle-Aged (40–64 yrs) | 114 | 38.0% |
| | Geriatric (≥ 65 yrs) | 94 | 31.3% |
| | Unrecorded / Missing | 2 | 0.7% |
| Age summary | Mean ± SD | 51.9 ± 20.4 years | Range 1–98 (n = 298) |
| Reference status (n = 300) | Normal / Unremarkable Screening | 185 | 61.7% |
| | Cardiopulmonary | 115 | 38.3% |
| | Abnormality | | |

## 3.2 Radiologist Inter-Reviewer Predictive Alignment

In the cohort of 300 consecutive studies subjected to direct dual-radiologist narrative over-read, independent evaluation of Asabia’s generated reports showed strong AI-radiologist concordance (Table 2). Reviewer 1 identified 24 discrepant cases out of 300 (concordance: 92.0%, 95% CI: [88.4%, 94.6%]), while Reviewer 2 identified 29 discrepant cases out of 300 (concordance: 90.3%, 95% CI: [86.5%, 93.2%]). The pooled average concordance was 91.2% (95% CI: [87.4%, 93.9%]).

## 3.3 Diagnostic Accuracy & Clinical Performance

The clinical diagnostic accuracy of Moremi Asabia for distinguishing normal from abnormal chest radiographs is summarized in Table 3. In the lead radiologist’s case-level evaluation, the model demonstrated high diagnostic performance across the validation cohort: binary diagnostic accuracy of 96.0% (95% CI: [93.1%, 97.7%]), clinical sensitivity of 93.9% (95% CI: [88.0%, 97.0%]), clinical specificity of 97.3% (95% CI: [93.8%, 98.8%]), and a positive predictive value (PPV) of 95.6% (95% CI: [90.1%, 98.1%]). The negative predictive value was 96.3% (95% CI: [92.5%, 98.2%]), with a balanced accuracy (mean of sensitivity and specificity) of 0.956.

In an exploratory analysis of Asabia Beta evaluated on the same cohort by expert radiologist review, the system achieved a detection rate of 96.7% (290 of 300 radiographs with zero missed findings), with missed abnormalities confined to subtle apical or costophrenic variations.

## 3.4 Clinical Discrepancy Characterization

A qualitative review of the discordant cases identified during expert radiologist over-read revealed two primary diagnostic scenarios driving discrepancies:

1. Subtle Pleural Effusions and Recess Blunting: Discrepancies were frequently observed in cases with trace or minimal blunting of the posterior or lateral costophrenic sulci ($< 150$ mL fluid). In ambulatory outpatients, subtle fluid layering can be masked by sub-optimal inspiratory effort, diaphragmatic tenting, or mild patient rotation. Asabia occasionally classified trace blunting as unremarkable when diaphragmatic contours remained largely preserved.

2. Healed Tuberculosis Sequelae vs. Active Infiltrates: In Ethiopian clinical practice, a substantial proportion of patients present with chronic architectural distortion, apical pleural capping, and fibrocalcific scarring from past pulmonary tuberculosis. Differentiating stable fibrotic bands from low-grade active consolidations represents an established radiological challenge. The model’s structured anatomical review successfully anchored chronic parenchymal changes in the majority of cases, though borderline apical opacities occasionally required clinical consensus adjudication.

Crucially, on normal screening examinations, Moremi Asabia demonstrated exceptional diagnostic restraint (97.3% specificity, Table 3), avoiding the false-positive alerts that frequently undermine clinical adoption in high-volume referral centers.

Table 2: Dual-radiologist predictive alignment for Moremi Asabia on the study cohort ($N = 300$).

| Clinical Reviewer | Discrepant | Match Rate | 95% Wilson CI |
|---|---|---|---|
| Radiologist 1 | 24 | 92.0% | [88.4%, 94.6%] |
| Radiologist 2 | 29 | 90.3% | [86.5%, 93.2%] |
| Pooled average | 26.5 | 91.2% | [87.4%, 93.9%] |

Table 3: Diagnostic performance of Moremi Asabia based on expert radiologist evaluation ($n = 300$).

| Diagnostic Metric | Contingency / Count | Clinical Value | 95% Wilson Score CI |
|---|---|---|---|
| A. Primary Radiologist Clinical Evaluation (Lead Reviewer: Senior Radiologist) | | | |
| Binary Diagnostic Accuracy | 288 / 300 | 96.0% | [93.1%, 97.7%] |
| Clinical Sensitivity (Abnormal Detection) | 108 / 115 | 93.9% | [88.0%, 97.0%] |
| Clinical Specificity (Normal Identification) | 180 / 185 | 97.3% | [93.8%, 98.8%] |
| Positive Predictive Value (PPV) | 108 / 113 | 95.6% | [90.1%, 98.1%] |
| Negative Predictive Value (NPV) | 180 / 187 | 96.3% | [92.5%, 98.2%] |
| Balanced Accuracy (Mean of Sensitivity and Specificity) | — | 0.956 | [0.928, 0.975] |
| Asabia Beta Exploratory Detection Rate | 290 / 300 Scans Free of Misses | 96.7% | [94.0%, 98.2%] |

# 4 Discussion

This study represents one of the first comprehensive, radiologist-audited evaluations of an African-developed multimodal vision-language model on authentic African clinical radiographs. Across authentic clinical studies from Ethiopia, Moremi Asabia demonstrated strong inter-radiologist predictive alignment ($> 90\%$), a clinical binary diagnostic accuracy of 96.0% (95% CI: [93.1%, 97.7%]), clinical sensitivity of 93.9% (95% CI: [88.0%, 97.0%]), clinical specificity of 97.3% (95% CI: [93.8%, 98.8%]), and a robust Positive Predictive Value of 95.6% (95% CI: [90.1%, 98.1%]).

## 4.1 Clinical Utility of High Positive Predictive Value

In resource-limited health facilities, a critical failure mode of automated diagnostic software is the generation of excessive false alarms, which rapidly induces clinician alert fatigue and drives unnecessary tertiary referrals. Under expert radiologist audit, Asabia achieved a clinical PPV of 95.6% (95% CI: [90.1%, 98.1%]). When the model flags an acute abnormality (such as pneumonia, pneumothorax, or large pleural effusion), it is clinically verified by expert consensus in over 9 out of 10 cases. This high precision makes the system viable as an emergency triaging filter in district clinics lacking resident radiologists.

## 4.2 Tackling the Post-TB Scarring Conundrum

Expert radiologist review confirmed that diagnostic discrepancies often stemmed from difficulty differentiating healed tuberculosis or inflammatory sequelae from active pulmonary infection. In endemic regions, 30.6%–40% of adult patients evaluated for respiratory symptoms carry residual fibrotic scarring, bronchiectasis, or calcified granulomas [4, 5]. Conventional CNN classifiers frequently misclassify these stable architectural changes as active consolidation. Asabia’s systematic multi-zone review provides a clear clinical advantage by separating technical positioning, chronic parenchymal changes, and acute consolidation, preventing unwarranted false-positive active tuberculosis diagnoses.

### 4.3 Resolution and Subtle Pathological Features

Clinical failure analysis demonstrated that while the model excels at gross thoracic morphology (cardiomegaly, large consolidations, and pneumothoraces), faint microstructural findings such as subtle miliary micronodules and non-displaced rib fractures represent challenging edge cases. Future iterations of multimodal models for thoracic radiography will benefit from enhanced multi-scale visual reasoning to resolve millimeter-scale details in subtle costophrenic recesses and apical regions without sacrificing overall reporting coherence.

### 4.4 Limitations

This evaluation has several limitations. First, the ground truth was derived from expert consensus interpretation of digital radiographs rather than paired computed tomography (CT) or microbiological sputum cultures. Second, the study is retrospective and uses data from Ethiopia only, and the 200 Batch 02 studies have not yet been radiologist-reviewed (Section 4.5). Third, average turnaround latency was 41.8 seconds per study over the public network. Future clinical integration into emergency triaging workflows will benefit from local faster model providers and parallel processing to achieve sub-10-second reporting.

### 4.5 Ongoing Work

Asabia reports have also been generated for a further 200 consecutive Ethio-CXR studies (Batch 02) through the automated pipeline described in Section 2.5. Across all 500 studies (Batch 01 and Batch 02), the pipeline recorded zero API failures, with a mean latency of 41.8 seconds per study and 224,013 output tokens in total. Batch 02 is awaiting the same dual-radiologist review as Batch 01. Beyond Batch 02, future work will extend this evaluation into a comprehensive two-arm study on a larger Ethio-CXR dataset.

## 5 Conclusion

Moremi Asabia achieves high diagnostic concordance ($> 90\%$), robust clinical sensitivity (93.9%), and exceptional positive predictive value (95.6%, 95% CI: [90.1%, 98.1%]) on authentic Ethiopian clinical radiographs. By reliably identifying normal radiographs (97.3% specificity) and enhanced performance in distinguishing old post-tuberculosis fibrotic scarring from acute disease through structured anatomical verification, the platform demonstrates clear clinical readiness to support diagnostic triage and expand radiologic capacity across Sub-Saharan Africa.

Continued refinement of Asabia, guided by expert radiologist feedback from Tiru-Rad and expanded Ethio-CXR annotation, is expected to further improve performance, particularly for subtle and complex pathological presentations. The next stage of this work is a comprehensive two-arm study on a larger dataset. minoHealth AI Labs and Tiru-Rad are committed to the ongoing collaboration required to realise the full diagnostic potential of Moremi AI across African healthcare settings.

## Author Contributions

Conceptualization & Study Design: Osman Tanko, Kibrom Haftu, Messay Gebrekidan, Darlington Akogo. AI Architecture & Asabia Development: Darlington Akogo, Osman Tanko, Joshua Opare-Boateng. Clinical Data Curation & Radiologist Review: Senior Radiologists. Empirical Batch Validation Pipeline & Confidence Interval Analysis: Kibrom Haftu. Clinical Discrepancy Analysis & Technical Deployment Profiling: Kibrom Haftu, Messay Gebrekidan. Manuscript Drafting & Critical Revision: Osman Tanko, Kibrom Haftu, Messay Gebrekidan, Darlington Akogo, Ewunate Assaye Kassaw.

## Competing Interests

The authors declare no competing interests.

# Appendix

Diagrams

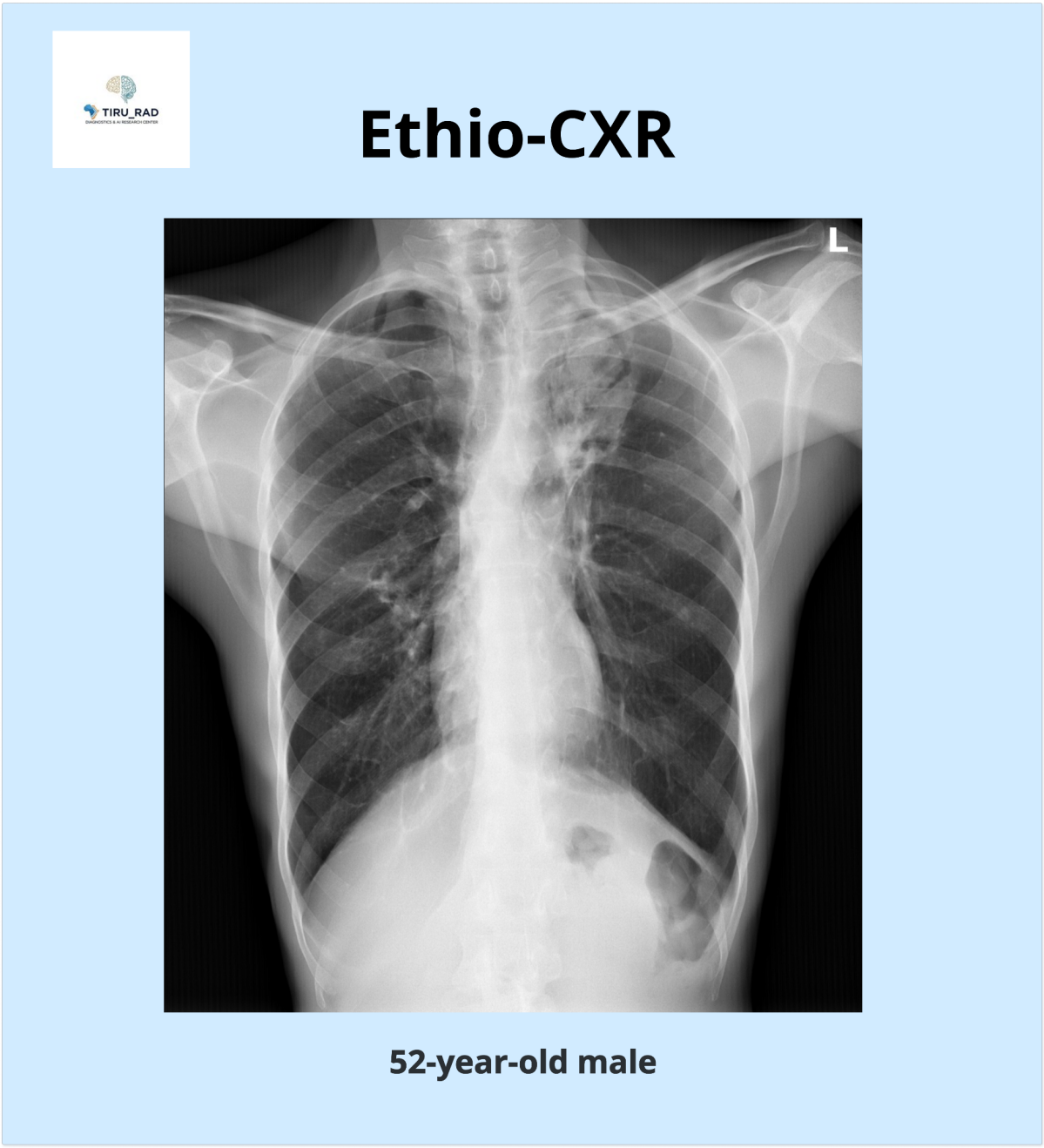

**Moremi Asabia - Response**

**Findings:**

• Lungs: There is a large, heterogeneous opacity in the left upper lobe with internal lucencies suggestive of cavitation. The margins are ill-defined and irregular. The left hilum appears bulky and slightly elevated, consistent with volume loss. The right lung is clear.

• Mediastinum: Trachea is central. Mediastinal width and cardiac silhouette are within normal limits.

• Pleura/Diaphragm: Both hemidiaphragms are well-defined, and costophrenic angles are sharp. No pleural effusion or pneumothorax.

• Bones/Soft Tissues: No acute bony abnormalities or soft tissue findings.

**Impression:**

1. Left upper lobe cavitary lesion, highly suspicious for active pulmonary tuberculosis or necrotizing malignancy.
2. Associated left hilar retraction likely secondary to volume loss from the upper lobe pathology.

**Recommendations:**

1. Clinical correlation with symptoms (e.g., cough, hemoptysis, weight loss, night sweats).
2. Sputum analysis for acid-fast bacilli (AFB) smear and culture.
3. Contrast-enhanced CT of the chest for further characterization of the lesion and assessment for mediastinal involvement.

Figure 2. Representative Ethio-CXR radiograph and the corresponding Asabia report, concordant with the reference standard.

TIRU_RAD

**Ethio-CXR**

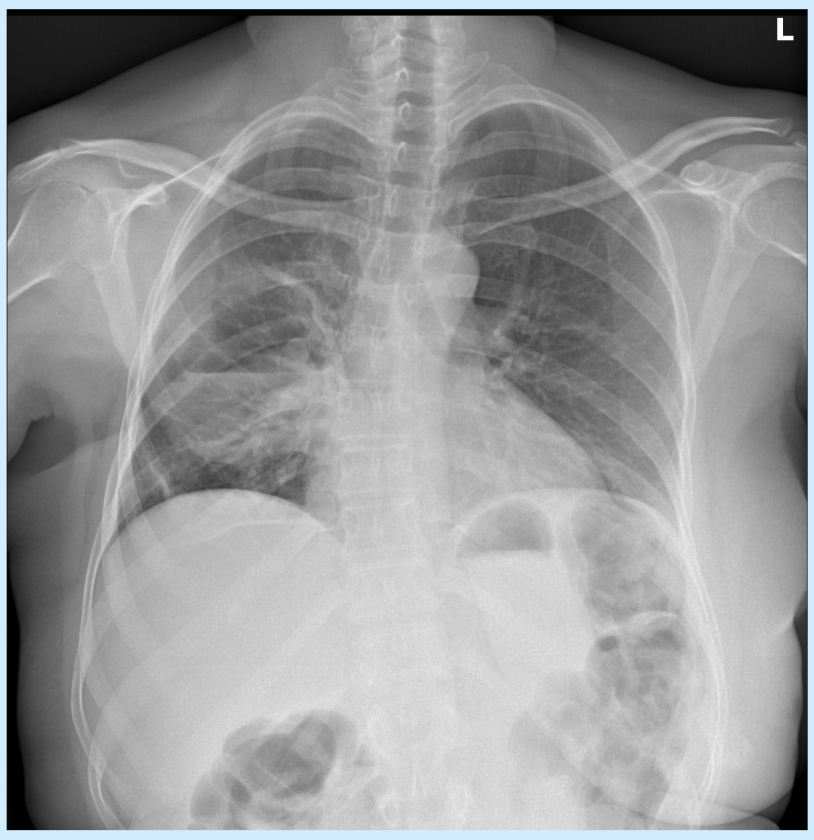

**40-year-old female**

**Moremi Asabia - Response**

**Findings:**

• Focal airspace opacity/consolidation in the right mid-to-lower lung zone, obscuring the right heart border (positive silhouette sign), localizing the pathology to the Right Middle Lobe (RML).
• The remainder of the lung fields are clear without evidence of other consolidations, masses, or effusions.
• Both hemidiaphragms are well-contoured with sharp costophrenic angles.
• Cardiac silhouette is normal in size.
• No acute bony abnormalities or soft tissue masses are noted.

**Impression:**

1. Right Middle Lobe (RML) Consolidation, most consistent with pneumonia.
2. No pleural effusion or pneumothorax.
3. Normal cardiac size and pulmonary vascularity.

**Recommendation:**

Clinical correlation with symptoms and inflammatory markers is advised. Follow-up imaging after treatment may be considered to confirm resolution.

Figure 3. Representative Ethio-CXR case with the corresponding Asabia report, showing systematic findings by anatomical region, a numbered impression and a recommendation. The report identifies right middle lobe consolidation consistent with pneumonia in a 40-year-old female concordant with the reference standard.

TIRU_RAD

**Ethio-CXR**

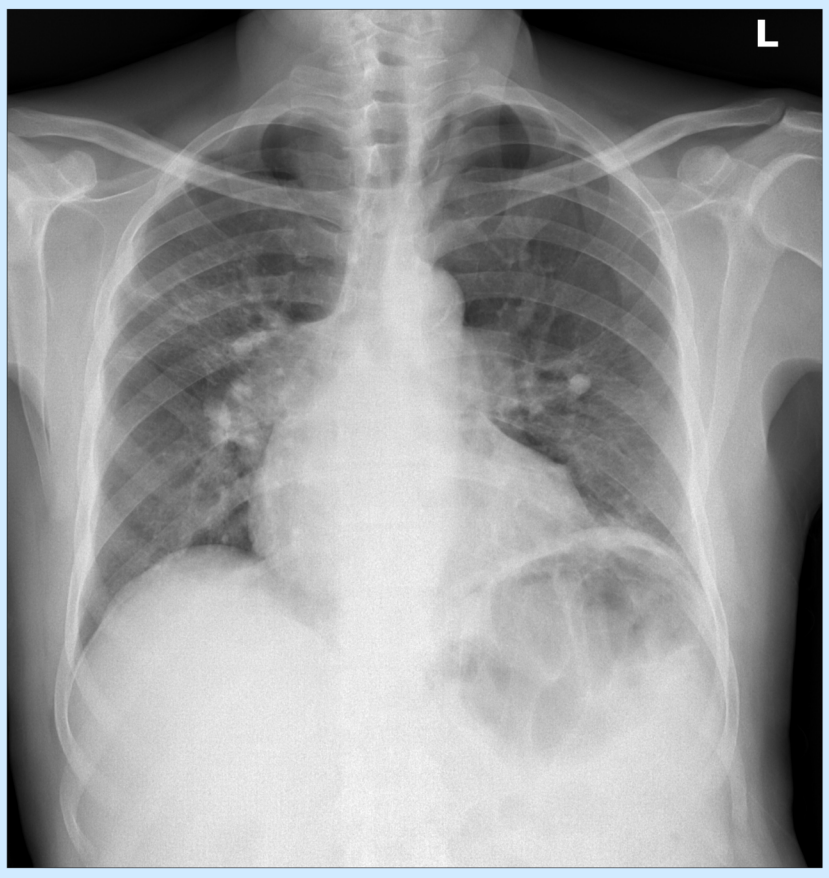

**67-year-old male**

**Moremi Asabia - Response**

**Findings:**

• Left Lung Nodule: A solitary, well-circumscribed, rounded nodular opacity measuring approximately 2-3 cm is noted in the left mid-lung zone. Margins appear relatively smooth. No obvious cavitation or calcification.
• Right Hilar Prominence: Increased density and prominence in the right hilar region.
• Cardiomegaly: Mild cardiac enlargement (cardiomegaly).
• Aortic Calcification: Prominent and mildly calcified aortic knob.
• Other: Clear costophrenic angles bilaterally. No pneumothorax. Adequate inspiration and penetration.

**Impression:**

1. Suspicious Left Lung Nodule: The solitary pulmonary nodule in the left mid-lung zone in a 67-year-old male is concerning for malignancy (e.g., primary bronchogenic carcinoma, metastasis) or a benign etiology (e.g., granuloma, hamartoma).
2. Right Hilar Prominence: Requires further evaluation to differentiate between prominent vasculature and hilar lymphadenopathy.
3. Mild Cardiomegaly: Suggests underlying cardiac pathology.

**Recommendations:**

• Comparison with prior imaging: Essential to assess nodule stability.
• CT Chest (with contrast): Strongly recommended for further characterization of the left lung nodule and evaluation of the right hilum.

Figure 4. Representative Ethio-CXR case with the corresponding Asabia report, showing systematic findings by anatomical region, a numbered impression and recommendations. The report identifies a solitary left mid-lung nodule with right hilar prominence and mild cardiomegaly in a 67-year-old male concordant with the reference standard.

# Ethio-CXR

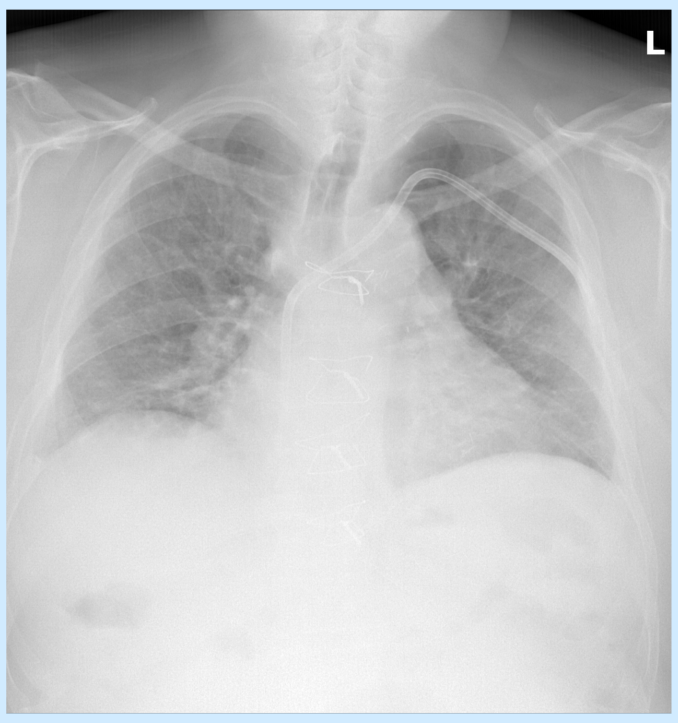

**73-year-old male**

**Moremi Asabia - Response**

**Findings:**

1. Status Post-Cardiac Surgery: Intact median sternotomy wires and mediastinal surgical clips.
2. Medical Device: Left-sided central venous catheter with tip in the superior vena cava (SVC).
3. Cardiovascular: Cardiomegaly with prominent pulmonary vasculature.
4. Pulmonary: Diffuse, bilateral, patchy opacities, most prominent in the mid-to-lower zones, consistent with pulmonary edema. Bilateral blunting of the costophrenic angles, suggestive of pleural effusions.

**Impression:**

Findings are most consistent with decompensated congestive heart failure (CHF), manifesting as cardiomegaly, pulmonary edema, and bilateral pleural effusions. The central venous catheter is appropriately positioned. Sternal wires are stable.

Figure 5. Representative Ethio-CXR radiograph and the corresponding Asabia report, concordant with the reference standard.